\documentclass[10pt,twocolumn,letterpaper]{article}

\usepackage[pagenumbers]{cvpr}
\usepackage{times}
\usepackage{helvet}
\usepackage{courier}
\usepackage[hyphens]{url}
\usepackage{graphicx}
\usepackage{natbib}
\usepackage{caption}
\usepackage{amsmath}
\definecolor{cvprblue}{rgb}{0.21,0.49,0.74}
\usepackage[pagebackref,breaklinks,colorlinks,allcolors=cvprblue]{hyperref}

\usepackage{algorithm}
\usepackage{algorithmic}
\usepackage{adjustbox}
\usepackage{bm}
\usepackage[margin=1in]{geometry}

\usepackage{amsfonts}

\usepackage{caption}
\usepackage{framed, multirow}
\usepackage{booktabs}
\usepackage{threeparttable}
\usepackage{array}
\newcolumntype{C}{>{\centering\arraybackslash}p{0.12\textwidth}} 
\newcolumntype{L}{>{\raggedright\arraybackslash}p{0.35\textwidth}}
\usepackage{newfloat}
\usepackage{listings}
\usepackage[accsupp]{axessibility}

\definecolor{cvprblue}{rgb}{0.21,0.49,0.74}
\usepackage[pagebackref,breaklinks,colorlinks,allcolors=cvprblue]{hyperref}

\def\paperID{*****}
\def\confName{CVPR}
\def\confYear{2026}

\title{Universal-to-Specific: Dynamic Knowledge-Guided Multiple Instance Learning for Few-Shot Whole Slide Image Classification}

\author{
Junjian Li$^{1}$,  Hulin Kuang$^{1}$, Jin Liu$^{1,2}$, Hailin Yue$^{1}$,  Mengshen He$^{1}$, and Jianxin Wang$^{1,2*}$ \\
$^1$  Hunan Provincial Key Lab on Bioinformatics, School of Computer Science and Engineering, \\
Central South University, Changsha 410083, Hunan, China  \\
$^2$ Xinjiang Engineering Research Center of Big Data and Intelligent Software, School of Software, \\
Xinjiang University, Urumqi 830091, China \\
}

\begin{document}
\maketitle
\begin{abstract}
Multiple Instance Learning (MIL) has emerged as the dominant paradigm for the analysis of gigapixel-scale Whole Slide Images (WSIs). However, recent methods leveraging guidance from Vision-Language Models often rely on static and universal pathological descriptions. This one-size-fits-all strategy fails to account for the vast morphological heterogeneity within individual WSIs, as its uniform guidance is not tailored to slide-specific visual evidence. To address this, we propose DyKo, a \textbf{Dy}namic \textbf{K}n\textbf{o}wledge-guided MIL framework that adapts universal knowledge to slide-specific evidence for few-shot WSI classification. The core of DyKo is the WSI-Adaptive Knowledge Instantiation module (WAKI). WAKI begins by identifying key visual prototypes within a specific WSI's histology. These slide-specific prototypes then serve as queries to retrieve relevant concepts from a pathology knowledge base. This retrieved knowledge is then used to synthesize unique, knowledge-instantiated features for each instance, effectively instantiating tailored guidance at the patch level. To ensure fidelity and prevent semantic drift, we introduce a Structural Consistency loss that enforces alignment between knowledge-instantiated and visual features. Comprehensive experiments on four public real-world cancer datasets demonstrate that DyKo achieves superior performance over state-of-the-art methods in few-shot pathology diagnosis. Code is available at \href{https://github.com/junjianli106/DyKo}{https://github.com/junjianli106/DyKo}.

\end{abstract}
    
\section{Introduction}
\label{sec:intro}

Histopathological analysis of Whole Slide Images (WSIs) remains the gold standard for cancer diagnosis and grading \cite{li2022darc,lee2023recent,yang2024scmil,li2025ca2cl,yi2025deep,yue2025bipartite}. However, the gigapixel resolution of these images, combined with the scarcity of pixel-level annotations, makes traditional supervised learning approaches infeasible. As a result, Multiple Instance Learning (MIL) has become the dominant paradigm for WSI analysis, where each slide is treated as a bag of instances and only slide-level labels are required for training \cite{chen2021whole,lu2021data,zhang2022dtfd,tang2023multiple,zhu2024dgr,zhang2025stadis,zhang2026CARE}.

The MIL paradigm has evolved from simple aggregation methods (e.g., MaxMIL, MeanMIL) to sophisticated frameworks that capture complex spatial relationships. Notably, attention-based models like ABMIL \cite{ilse2018attention} leverage dynamic weighting to emphasize diagnostically critical regions. Meanwhile, clustering-driven approaches such as CLAM \cite{lu2021data} and MiCo \cite{li2025mico} capture intra-class variations through subtype-specific feature learning. Similarly, graph-based techniques like PatchGCN \cite{chen2021whole} and WiKG \cite{li2024dynamic} encode tissue structures as spatial graphs with learnable edge relationships. Despite these advances, conventional MIL methods are constrained by their reliance on visual features, which impedes their semantic understanding.

The advent of large-scale Vision-Language Models (VLMs) has established a new paradigm for WSI analysis by integrating visual and textual knowledge. Domain-specific VLMs such as QuiltNet \cite{ikezogwo2023quilt}, CONCH \cite{lu2024visual}, and TITAN \cite{ding2024titan} exhibit remarkable zero-shot capabilities by training on extensive pathology image-text datasets. However, adapting these models for specific downstream tasks often requires either extensive fine-tuning or sophisticated parameter-efficient adaptation. To address this challenge, prompt-based learning has emerged as a promising strategy that allows pretrained VLMs to adapt through simple textual or visual cues. Notably, recent methods like TOP \cite{qu2023rise}, ViLa-MIL \cite{shi2024vila}, and FOCUS \cite{guo2025focus} demonstrate that task-specific linguistic prompts can effectively guide model predictions. Typically, these approaches align visual instances with a fixed set of class-level descriptions or a pre-defined pool of pathological concepts.

However, existing prompt-based frameworks suffer from a key limitation: the linguistic knowledge provided is static and universal across the entire dataset. Whether using coarse-grained categorical descriptions or curated fine-grained concepts, the resulting knowledge remains fixed for a given diagnostic task and is applied uniformly to all WSIs. This \textit{one-size-fits-all} paradigm overlooks the inherent morphological heterogeneity across WSIs. More critically, the guidance provided to VLMs lacks dynamic adaptation to each WSI's distinctive visual patterns. This lack of WSI-specific adaptation ultimately constrains their potential for precision pathology.

To address this limitation, we propose DyKo, a novel \textbf{Dy}namic \textbf{K}n\textbf{o}wledge-guided MIL framework that transitions from static prompting to WSI-adaptive knowledge instantiation. DyKo dynamically instantiates a set of fine-grained concepts tailored to the unique visual content of each WSI. However, this semantic enrichment process carries the risk of semantic drift, where the instantiated features could become detached from their visual origins. To counteract this, we introduce a Structural Consistency loss to enforce structural alignment between the original visual features and their synthesized semantic counterparts. Finally, a Dual-Stream Cross-Attention module fuses the knowledge-instantiated and visual features to yield a final prediction. The main contributions are summarized as follows:
\begin{itemize}
\item We propose DyKo, a novel MIL framework that transitions from static prompting to WSI-adaptive knowledge instantiation. Unlike prior methods that use static, universal descriptions, DyKo tailors semantic guidance to the unique visual content of each WSI, thereby addressing morphological heterogeneity.
\item We introduce a Structural Consistency loss to mitigate semantic drift. This objective strengthens the structural consistency between knowledge-instantiated features and original visual features, ensuring that the dynamically generated knowledge remains faithfully grounded in the visual evidence.
\item We conduct extensive experiments on four public real-world cancer datasets. The results demonstrate that DyKo consistently outperforms state-of-the-art methods in few-shot WSI classification, highlighting its robustness and effectiveness in data-scarce scenarios.
\end{itemize}

\section{Related work}
\label{sec:related_works}

\indent\textbf{Multiple Instance Learning for WSI Analysis}. 
MIL offers an effective paradigm for analyzing WSIs, wherein each WSI is conceptualized as a bag of thousands of unlabeled instances with supervision provided only at the bag level \cite{ilse2018attention,li2021dual,chen2021whole,zhang2022dtfd,javed2022additive,yang2024mambamil,zhang20252dmamba,li2025domain}. Early MIL methods (e.g. Mean/MaxMIL) employ simple pooling schemes that struggle to capture fine-grained heterogeneity. Attention-based MIL (ABMIL) \cite{ilse2018attention} introduces dynamic instance weighting to enable the soft selection of diagnostically relevant regions. A distinct line of work emerges to capture intra-class morphological diversity using clustering. CLAM \cite{lu2021data} combines clustering with attention to learn subtype-specific features, while MiCo \cite{li2025mico} employs context-aware multi-stage clustering to model long-range spatial dependencies. Concurrently, the advent of Transformers leads to methods like TransMIL \cite{shao2021transmil}, which leverage self-attention to effectively capture global context. Graph-based models offer another perspective by representing WSIs as spatial graphs. For example, WiKG \cite{li2024dynamic} dynamically infers graph edges to better capture complex tissue architectures.

\indent\textbf{Vision-Language Models for Few shot WSI Analysis}. 
The advent of large-scale VLMs like CLIP \cite{radford2021learning} has spurred the development of domain-specific models for computational pathology, including QuiltNet \cite{ikezogwo2023quilt}, CONCH \cite{lu2024visual}, and TITAN \cite{ding2024titan}. These models, pre-trained on extensive histopathology image-text pairs, have established a strong foundation for various downstream tasks. To mitigate the reliance on large-scale paired datasets, recent researchs \cite{qu2023rise, shi2024vila, shi2024cod, fu2024fast, guo2025focus, han2025mscpt} have shifted towards prompt-based and few-shot learning. Methodologies such as TOP \cite{qu2023rise}, and ViLa-MIL \cite{shi2024vila} explore multi-level and multi-scale prompting strategies to adapt VLMs in data-scarce scenarios. Building on this, several works utilize LLMs to generate richer, multi-scale pathological descriptions. For instance, CoD-MIL \cite{shi2024cod} proposes a "Chain-of-Diagnosis" prompt inspired by Chain-of-Thought, which decomposes the diagnostic process into progressive sub-processes from low to high magnification. Another line of work has focused on building static knowledge pools; for instance, TQx \cite{nguyen2024towards} constructs a dataset-wide concept pool for retrieval (mainly validated at patch level), and ConcepPath \cite{zhao2024aligning} further leverages expert concepts induced from medical literature (via LLMs) to guide hierarchical feature aggregation for WSI classification. Other approaches, like FOCUS \cite{guo2025focus}, focus on refining feature aggregation through language-guided patch selection. However, a critical limitation persists: these methods, whether using prompt-based guidance or a fixed knowledge pool, rely on static, universal descriptions. This \textit{one-size-fits-all} strategy applies an identical description to all WSI, failing to address their inherent morphological heterogeneity and thus limiting the potential for precise, WSI-specific analysis.

\section{Method}

\begin{figure*}[t!]
\centerline{\includegraphics[width=1\textwidth]{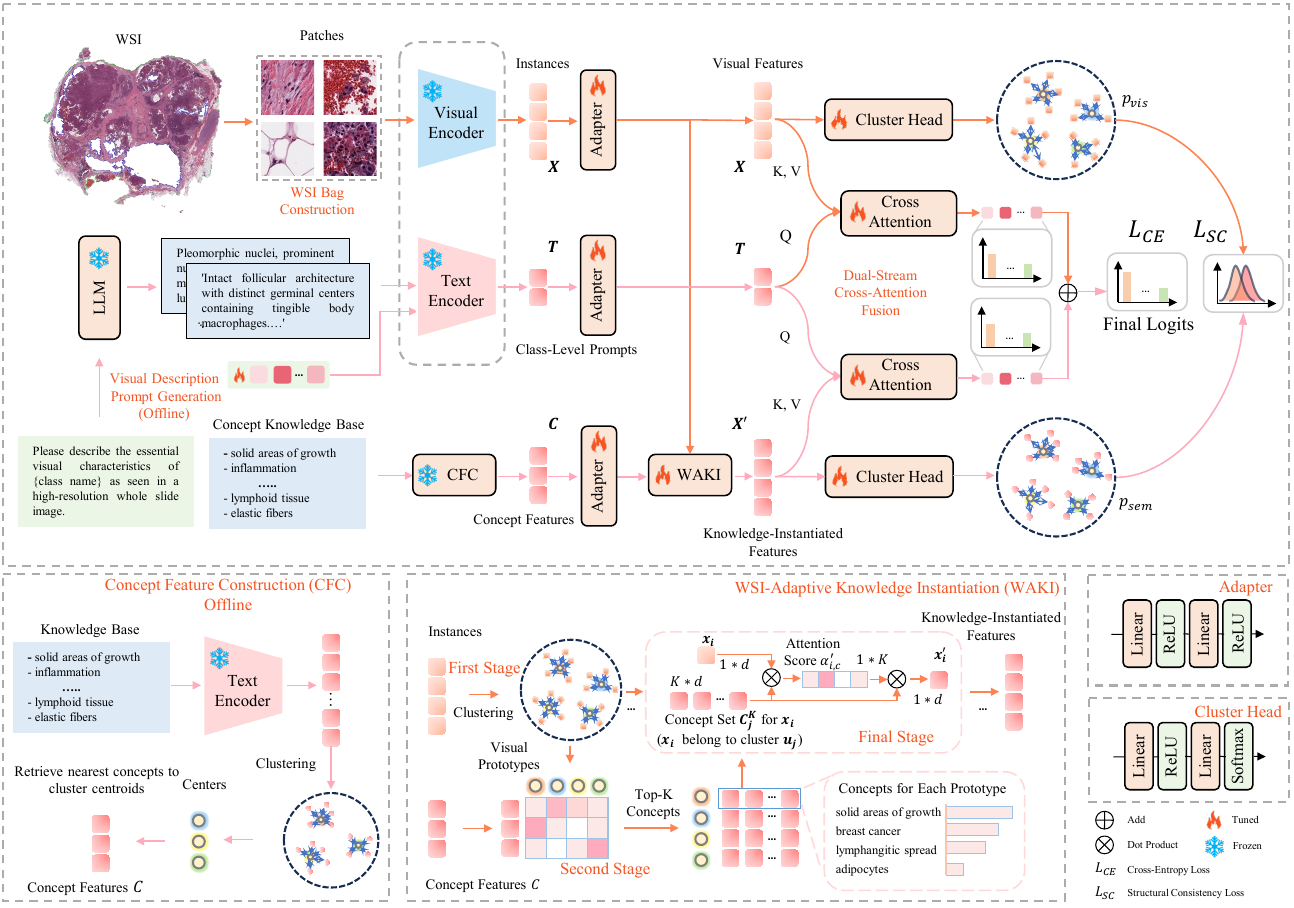}}
\caption{The overview of DyKo, which consists of three key components: (1) the WSI-Adaptive Knowledge Instantiation module, which identifies visual prototypes within a WSI and retrieves WSI-specific pathological concepts from a knowledge base to generate knowledge-instantiated features; (2) a Dual-Stream Cross-Attention Fusion module that integrates knowledge-instantiated features with visual features using class-level pathological descriptions to produce context-aware representations; and (3) a Structural Consistency loss to align visual and conceptual spaces, mitigating semantic drift.}
\label{fig1}
\end{figure*}

\subsection{Overview}

We present DyKo, a novel MIL framework designed to enhance WSI-level diagnosis by dynamically enriching visual instance features with fine-grained pathological concepts. As shown in Figure.\ref{fig1}, DyKo first distills a WSI's instance into a set of visual prototypes through clustering. These data-derived prototypes then guide selective retrieval from a pathology knowledge base, enabling context-aware knowledge association. The retrieved concepts are used to synthesize knowledge-instantiated features for each instance. Both these features and the original visual features are then processed by a dual-stream cross-attention fusion module. Crucially, DyKo employs Structural Consistency loss to preserve structural consistency between visual and conceptual spaces to mitigate semantic drift.

\subsection{WSI Bag Construction}
For each WSI \(\boldsymbol{W}_{i}\), we first crop the tissue regions into $N$ non-overlapping patches, where $N$ varies per WSI. We then use the vision encoder (CONCH v1.5) from the TITAN foundation model \cite{ding2024titan} to extract a \(d\)-dimensional feature vector for each patch. This process yields a feature matrix \(X_{i} \in \mathbb{R}^{N \times d}\) for each WSI. For clarity, the subscript \(i\) is omitted in subsequent descriptions.

\subsection{Concept Feature Construction}
We construct a set of pathological concept features, $\boldsymbol{C}$, through an offline refinement pipeline that transforms raw pathological entities into discriminative semantic representations. This process leverages the Quilt-1M dataset \cite{ikezogwo2023quilt}, a large-scale corpus comprising over one million histopathology image-text pairs. 
To isolate relevant information, we first filter Quilt-1M’s textual entities using expert-validated, domain-specific keywords to extract a candidate pool of pathological concepts. These concepts are then encoded into $d$-dimensional feature vectors using the text encoder of TITAN, a vision-language model pre-trained on paired pathology images and reports. 
To distill compact and representative concepts, we apply K-means with $N_{C}$ clusters to the concept embeddings. We then select the single nearest concept to each of the $N_{C}$ cluster centroids, forming the final concept feature set $\boldsymbol{C} \in \mathbb{R}^{N_{C} \times d}$.

\subsection{Generation of Class-Level Prompts}
Following established practices \cite{shi2024vila, guo2025focus}, we generate class-level pathological descriptions for each cancer subtype to serve as prior knowledge. To achieve this, we employ a unified knowledge query prompt: "\textit{Describe the core visual features of \{class name\} in high-resolution whole-slide images}". This prompt is then input into large language models (e.g., Cluade, ChatGPT) to produce class-level textual descriptions enriched with domain-specific morphological characteristics. LLMs are used only for a one-time, offline generation of class-level text prompts. The generated descriptions for each class $k$ are first encoded into fixed textual prompt embeddings, denoted as $\boldsymbol{T}_{static}^{k} \in \mathbb{R}^{t_1 \times d}$. These static embeddings are then concatenated with a set of learnable prompt vectors $\boldsymbol{T}_{learn} \in \mathbb{R}^{t_2 \times d}$, forming a combined prompt input sequence $\boldsymbol{T}_{input}^{k} \in \mathbb{R}^{(t_1 + t_2) \times d}$. For each class $k$, TITAN encodes $\boldsymbol{T}_{input}^{(k)}$ into $\boldsymbol{t}^{(k)} \in \mathbb{R}^{d}$, and stacking over $n_{\text{cls}}$ classes forms $\boldsymbol{T}\in\mathbb{R}^{n_{\text{cls}}\times d}$.

\subsection{WSI-Adaptive Knowledge Instantiation}

The core of DyKo is the WSI-Adaptive Knowledge Instantiation (WAKI), which overcomes the limitation of static knowledge injection by dynamically adapting pathological concepts to each individual WSI. Unlike prior prompt-based MIL methods that rely on a \emph{fixed} and \emph{universal} concept set shared by all WSIs, WAKI generates tailored textual representations for each visual patch through a pipeline designed to ensure fine-grained alignment between visual patterns and domain knowledge. Specifically, the semantic concepts are generated uniquely for each WSI: it first clusters patches within the current slide to obtain slide-specific visual prototypes, and then performs prototype-conditioned retrieval from a large-scale concept pool. Consequently, even two WSIs from the same class retrieve distinct and tailored concept sets. 

The first stage of WAKI identifies a set of visual prototypes that are representative of the specific content of each WSI. To this end, for a given WSI, on-the-fly K-means clustering is performed on its instance features $\boldsymbol{X}$ to partition them into $M$ distinct clusters. This clustering process assigns each instance feature $\boldsymbol{x}_i$ to exactly one cluster $S_j$. The centroid of each cluster, which serves as a visual prototype $\boldsymbol{u}_j$, is then computed as:
\begin{align}
\boldsymbol{u}_j = \frac{1}{|S_j|} \sum_{\boldsymbol{x}_i \in S_j} \boldsymbol{x}_i,
\end{align}
where $S_j$ denotes the set of instances assigned to the $j$-th cluster. Thus, every instance $\boldsymbol{x}_i$ becomes uniquely associated with the prototype $\boldsymbol{u}_j$ of its assigned cluster.

In the second stage, these WSI-specific prototypes are used as queries to retrieve relevant concepts from the concept features $\boldsymbol{C}$. For each prototype $\boldsymbol{u}_j$, the indices of its Top-$K$ most semantically similar concepts are identified via cosine similarity: 
\begin{align}
\mathcal{I}_j = \underset{m \in \{1, \dots, N_{C}\}}{\text{arg top-k}} (\text{sim}(\boldsymbol{u}_j, \boldsymbol{c}_m)).
\end{align}
This step yields an prototype-specific concept set $\boldsymbol{C}_{u_{j}}^K = \{\boldsymbol{c}_m \mid m \in \mathcal{I}_j\}$, which contains the most pertinent knowledge for that visual prototype.

The final stage synthesizes a knowledge-instantiated textual counterpart $\boldsymbol{x}'_i$ for each visual instance $\boldsymbol{x}_i$. First, each instance $x_{i}$ is already   associated to its nearest visual prototype $\boldsymbol{u}_j$. We then use the corresponding concept set $\boldsymbol{C}_{u_{j}}^K$ to compute an attention score over its concepts for that instance:
\begin{align} 
\alpha_{i,c}=\frac{\exp(\text{sim}(\boldsymbol{x}_i, \boldsymbol{c}) / \tau)}{\sum_{\boldsymbol{c}' \in \boldsymbol{C}_{u_{j}}^K} \exp(\text{sim}(\boldsymbol{x}_i, \boldsymbol{c}') / \tau)}, \quad \forall c \in \boldsymbol{C}_{u_{j}}^K,
\end{align}
where $\tau$ is a temperature parameter. The textual counterpart $\boldsymbol{x}'_i$ is then generated as the attention-weighted aggregation of these concept vectors:
\begin{align} 
\boldsymbol{x}'_i = \sum_{\boldsymbol{c} \in \boldsymbol{C}_{u{j}}^K} \alpha_{i,\boldsymbol{c}} \cdot \boldsymbol{c},
\end{align}
This synthesis process transforms the original visual feature matrix $\boldsymbol{X}$ into a Knowledge-Instantiated matrix $\boldsymbol{X}' \in \mathbb{R}^{N \times d}$. Each row $\boldsymbol{x}'_i$ in this new matrix encodes domain-aligned knowledge tailored to the local visual context of its corresponding patch.

\subsection{Dual-Stream Cross-Attention Fusion and Classification}
To effectively integrate visual features and knowledge-instantiated features, we introduce a Dual-Stream Cross-Attention Fusion (DSCA) module. The DSCA utilizes class-level prompts as queries to simultaneously interrogate both the visual and conceptual feature streams, ensuring the feature aggregation process is semantically guided by task-specific knowledge. The prompt representation $\boldsymbol{T}$ serves as the query matrix for two parallel cross-attention mechanisms.

In the visual stream, the instance features $\boldsymbol{X}$ are processed through a cross-attention layer, where the prompt representation $\boldsymbol{T}$ attends to the visual features $\boldsymbol{X}$. This enables the model to identify and emphasize visual regions that correlate with high-level pathological descriptions, highlighting diagnostically relevant morphological patterns. The resulting context-aware visual representation is computed as:
\begin{align}
\boldsymbol{F}_{vis} = \text{CrossAttn}(\boldsymbol{T}, \boldsymbol{X}, \boldsymbol{X}).
\end{align}

Simultaneously, the conceptual stream processes WSI-specific semantic features $\boldsymbol{X}'$ via a cross-attention layer, where $\boldsymbol{T}$ likewise attends to these enriched features. This operation extracts the most relevant WSI-specific concepts that align with the class descriptions, producing a context-aware conceptual representation:
\begin{align}
\boldsymbol{F}_{con} = \text{CrossAttn}(\boldsymbol{T}, \boldsymbol{X}', \boldsymbol{X}').
\end{align}

The dual-stream outputs are then fused through element-wise addition to produce a slide-level feature vector $\boldsymbol{F}_{fused}$:
\begin{align}
\boldsymbol{F}_{fused} = \boldsymbol{F}_{vis} + \boldsymbol{F}_{con}.
\end{align}
This fused representation is fed into a linear classifier for final predictions, with the entire model being optimized end-to-end using cross-entropy loss ($\mathcal{L}_{CE}$).

\subsection{Cross-Modal Consistency}
The current knowledge instantiation process has two critical limitations: (1) The knowledge instantiation process lacks explicit constraint mechanisms between knowledge-instantiated features and original visual features, potentially leading to gradual divergence from the morphological foundation and the emergence of pseudo-concepts unsupported by histological evidence (i.e., semantic drift); (2) Existing concept feature generation processes fail to adequately ensure task relevance, resulting in a feature space cluttered with redundant concepts that are irrelevant to diagnostic tasks.

To mitigate this, we propose a structural consistency mechanism between visual-textual feature spaces, grounded in the hypothesis that patch groupings based on pathological concepts should maintain topological alignment with their visual pattern distributions. Implemented through Structural Consistency (SC) loss, this module employs dual parallel cluster heads to generate probability distributions over a shared latent space. The cluster head adopts an “FC-ReLU-FC-Softmax” structure, where FC represents a fully connected layer and ReLU is the activation function. These heads generate the final probability distributions: $\boldsymbol{p}_\text{vis}$ from visual features and $\boldsymbol{p}_\text{sem}$ from knowledge-enhanced features.

To anchor the knowledge-instantiated semantics ($p_{sem}$) firmly to the visual evidence ($p_{vis}$), we treat the visual distribution $p_{vis}$ as the target and force $p_{sem}$ to match it. This is achieved by minimizing the Kullback-Leibler (KL) divergence:
\begin{align}
\mathcal{L}_{SC} = D_{\text{KL}}(\boldsymbol{p}_\text{sem} \ || \ \boldsymbol{p}_\text{vis})
\end{align}
This loss function serves dual purposes: (1) regularizing the visual feature space to preserve conceptual relevance, and (2) anchoring knowledge-derived semantics in visual evidence, thereby preventing semantic drift.

DyKo is trained end-to-end by optimizing a composite objective function $\mathcal{L} = \mathcal{L}_{CE} + \lambda \mathcal{L}_{SC}$, which balances the classification objective with the SC loss to ensure both diagnostic accuracy and cross-modal consistency. For clarity, the key mathematical notations used throughout our method are summarized in \textbf{Appendix Table 1}.

\section{Experiments and Results}
\subsection{Datasets and Implementation Details}

\begingroup
\setlength{\tabcolsep}{8pt}
\renewcommand{\arraystretch}{1.18}
\begin{table*}[t!]
\centering
\caption{Few-shot results on CAMELYON16, NSCLC, UBC, and RCC datasets under 4-shot, 8-shot, and 16-shot settings.}
\begin{adjustbox}{width=\textwidth}
\scalebox{1}{
\begin{tabular}{c|c|ccc c ccc c ccc}
\toprule
\toprule
\multirow{2}{*}{\textbf{Dataset}} & \multicolumn{1}{c}{\multirow{2}{*}{\textbf{Methods}}} & \multicolumn{3}{c}{\textbf{4-shot}} &  &\multicolumn{3}{c}{\textbf{8-shot}} &  & \multicolumn{3}{c}{\textbf{16-shot}} \\
\cline{3-5} \cline{7-9} \cline{11-13}
& & AUC & F1 & ACC & & AUC & F1 & ACC & & AUC & F1 & ACC\\
\midrule
\midrule
\multirow{9}{*}{\rotatebox[origin=c]{90}{\textbf{CAMELYON16 (2 classes)}}} 
& ABMIL (18’ICML) & $0.587_{\pm 0.11}$ & $0.538_{\pm 0.11}$ & $0.570_{\pm 0.13}$ & & $0.746_{\pm 0.05}$ & $0.718_{\pm 0.02}$ & $0.746_{\pm 0.01}$ & & $0.794_{\pm 0.15}$ & $0.725_{\pm 0.24}$ & $0.754_{\pm 0.21}$ \\
& TransMIL (21’NeurIPS)& $0.573_{\pm 0.10}$ & $0.529_{\pm 0.05}$ & $0.587_{\pm 0.07}$ & & $0.645_{\pm 0.10}$ & $0.599_{\pm 0.09}$ & $0.641_{\pm 0.07}$ & & $0.674_{\pm 0.16}$ & $0.640_{\pm 0.14}$ & $0.665_{\pm 0.14}$ \\

& RRTMIL (24’CVPR) & $0.581_{\pm 0.14}$ & $0.542_{\pm 0.09}$ & $0.636_{\pm 0.07}$ & & $0.718_{\pm 0.08}$ & $0.667_{\pm 0.04}$ & $0.696_{\pm 0.03}$ & & $0.900_{\pm 0.05}$ & $0.834_{\pm 0.08}$ & $0.845_{\pm 0.08}$ \\
& WiKG (24’CVPR) & $0.668_{\pm 0.05}$ & $0.610_{\pm 0.03}$ & $0.655_{\pm 0.02}$ & & $0.795_{\pm 0.09}$ & $0.704_{\pm 0.05}$ & $0.731_{\pm 0.05}$ & & $0.832_{\pm 0.05}$ & $0.786_{\pm 0.05}$ & $0.806_{\pm 0.04}$ \\
& MiCo (25’MICCAI) & $0.666_{\pm 0.09}$ & $0.626_{\pm 0.09}$ & $0.678_{\pm 0.07}$ & & $0.771_{\pm 0.06}$ & $0.690_{\pm 0.05}$ & $0.713_{\pm 0.06}$ & & $0.907_{\pm 0.07}$ & $0.878_{\pm 0.08}$ & $0.893_{\pm 0.07}$ \\

& TopMIL (23’NeurIPS) & $0.695_{\pm 0.12}$ & $0.616_{\pm 0.13}$ & $0.655_{\pm 0.11}$ & & $0.854_{\pm 0.16}$ & $0.799_{\pm 0.20}$ & $0.849_{\pm 0.12}$ & & $0.922_{\pm 0.03}$ & $0.888_{\pm 0.05}$ & $0.895_{\pm 0.04}$ \\
& ViLaMIL (24’CVPR) & $0.798_{\pm 0.13}$ & $0.752_{\pm 0.14}$ & $0.779_{\pm 0.12}$ & & $0.904_{\pm 0.02}$ & $0.840_{\pm 0.04}$ & $0.845_{\pm 0.04}$ & & $0.927_{\pm 0.02}$ & $\underline{0.902_{\pm 0.04}}$ & $\underline{0.913_{\pm 0.03}}$ \\
&ConcepPath (24’npj Digit Med) & $0.804_{\pm 0.14}$ & $0.750_{\pm 0.14}$ & $0.783_{\pm 0.12}$  & & $0.910_{\pm 0.02}$ & $0.877_{\pm 0.02}$ & $0.890_{\pm 0.02}$ & & $0.920_{\pm 0.04}$ & $0.894_{\pm 0.06}$ & $0.903_{\pm 0.06}$ \\

& FOCUS (25’CVPR) & $\underline{0.831_{\pm 0.11}}$ & $\underline{0.792_{\pm 0.15}}$ & $\underline{0.833_{\pm 0.10}}$ & & $\underline{0.918_{\pm 0.05}}$ & $\underline{0.888_{\pm 0.03}}$ & $\underline{0.899_{\pm 0.02}}$ & & $\underline{0.934_{\pm 0.03}}$ & $0.898_{\pm 0.02}$ & $0.907_{\pm 0.02}$ \\
& DyKo (Ours) & $\bm{0.871_{\pm 0.11}}$ & $\bm{0.827_{\pm 0.08}}$ & $\bm{0.841_{\pm 0.07}}$ & & $\bm{0.956_{\pm 0.02}}$ & $\bm{0.923_{\pm 0.02}}$ & $\bm{0.930_{\pm 0.01}}$ & & $\bm{0.961_{\pm 0.03}}$ & $\bm{0.943_{\pm 0.01}}$ & $\bm{0.948_{\pm 0.01}}$ \\
\midrule
\multirow{9}{*}{\rotatebox[origin=c]{90}{\textbf{NSCLC (2 classes)}}} 
& ABMIL (18’ICML) & $0.872_{\pm 0.05}$ & $0.773_{\pm 0.06}$ & $0.780_{\pm 0.05}$ & & $0.933_{\pm 0.02}$ & $0.851_{\pm 0.04}$ & $0.852_{\pm 0.04}$ & & $0.938_{\pm 0.03}$ & $0.869_{\pm 0.02}$ & $0.870_{\pm 0.02}$ \\
& TransMIL (21’NeurIPS)& $0.895_{\pm 0.03}$ & $0.779_{\pm 0.03}$ & $0.784_{\pm 0.03}$ & & $0.931_{\pm 0.03}$ & $0.840_{\pm 0.02}$ & $0.841_{\pm 0.02}$ & & $\underline{0.947_{\pm 0.02}}$ & $0.872_{\pm 0.04}$ & $0.873_{\pm 0.04}$ \\
& RRTMIL (24’CVPR) & $0.869_{\pm 0.01}$ & $0.780_{\pm 0.02}$ & $0.783_{\pm 0.02}$ & & $0.904_{\pm 0.03}$ & $0.832_{\pm 0.04}$ & $0.833_{\pm 0.04}$ & & $0.940_{\pm 0.02}$ & $0.873_{\pm 0.03}$ & $0.874_{\pm 0.03}$ \\
& WiKG (24’CVPR) & $0.809_{\pm 0.03}$ & $0.724_{\pm 0.05}$ & $0.731_{\pm 0.04}$ & & $0.874_{\pm 0.02}$ & $0.779_{\pm 0.02}$ & $0.779_{\pm 0.02}$ & & $0.897_{\pm 0.02}$ & $0.811_{\pm 0.03}$ & $0.811_{\pm 0.03}$ \\
& MiCo (25’MICCAI) & $0.894_{\pm 0.04}$ & $0.789_{\pm 0.04}$ & $0.793_{\pm 0.04}$ & & $0.933_{\pm 0.01}$ & $0.850_{\pm 0.03}$ & $0.850_{\pm 0.03}$ & & $0.943_{\pm 0.02}$ & $0.862_{\pm 0.03}$ & $0.862_{\pm 0.03}$ \\

& TopMIL (23’NeurIPS) & $0.831_{\pm 0.03}$ & $0.757_{\pm 0.03}$ & $0.758_{\pm 0.03}$ & & $0.924_{\pm 0.01}$ & $0.839_{\pm 0.03}$ & $0.840_{\pm 0.03}$ & & $0.940_{\pm 0.02}$ & $0.847_{\pm 0.03}$ & $0.849_{\pm 0.03}$ \\
& ViLaMIL (24’CVPR)  & $0.890_{\pm 0.01}$ & $\underline{0.830_{\pm 0.03}}$ & $\underline{0.832_{\pm 0.03}}$ & & $0.930_{\pm 0.02}$ & $\underline{0.867_{\pm 0.02}}$ & $\underline{0.867_{\pm 0.02}}$ & & $0.936_{\pm 0.02}$ & $\underline{0.878_{\pm 0.03}}$ & $\underline{0.878_{\pm 0.03}}$ \\
&ConcepPath (24’npj Digit Med) & $0.895_{\pm 0.03}$ & $0.765_{\pm 0.07}$ & $0.775_{\pm 0.06}$ & & $\underline{0.939_{\pm 0.02}}$ & $0.848_{\pm 0.03}$ & $0.849_{\pm 0.03}$ & & $0.945_{\pm 0.02}$ & $0.873_{\pm 0.03}$ & $0.874_{\pm 0.03}$ \\

& FOCUS (25’CVPR) & $\underline{0.908_{\pm 0.02}}$ & $0.824_{\pm 0.04}$ & $0.828_{\pm 0.04}$ & & $0.938_{\pm 0.01}$ & $0.866_{\pm 0.01}$ & $0.866_{\pm 0.01}$ & & $0.944_{\pm 0.02}$ & $0.876_{\pm 0.03}$ & $0.877_{\pm 0.03}$ \\
& DyKo (Ours) & $\bm{0.932_{\pm 0.01}}$ & $\bm{0.860_{\pm 0.02}}$ & $\bm{0.861_{\pm 0.02}}$ & & $\bm{0.953_{\pm 0.02}}$ & $\bm{0.883_{\pm 0.03}}$ & $\bm{0.883_{\pm 0.03}}$ & & $\bm{0.960_{\pm 0.01}}$ & $\bm{0.903_{\pm 0.02}}$ & $\bm{0.903_{\pm 0.02}}$ \\
\midrule
\multirow{9}{*}{\rotatebox[origin=c]{90}{\textbf{UBC (5 classes)}}}
& ABMIL (18’ICML) & $0.886_{\pm 0.02}$ & $0.642_{\pm 0.06}$ & $0.628_{\pm 0.09}$ & & $0.915_{\pm 0.02}$ & $0.660_{\pm 0.05}$ & $0.700_{\pm 0.04}$ & & $0.939_{\pm 0.02}$ & $0.755_{\pm 0.04}$ & $0.778_{\pm 0.04}$ \\
& TransMIL (21’NeurIPS)& $0.875_{\pm 0.01}$ & $0.585_{\pm 0.05}$ & $0.600_{\pm 0.06}$ & & $0.922_{\pm 0.03}$ & $0.714_{\pm 0.03}$ & $0.728_{\pm 0.02}$ & & $0.936_{\pm 0.02}$ & $0.754_{\pm 0.05}$ & $0.775_{\pm 0.05}$ \\
& RRTMIL (24’CVPR) & $\underline{0.899_{\pm 0.01}}$ & $0.622_{\pm 0.04}$ & $0.635_{\pm 0.07}$ & & $0.922_{\pm 0.02}$ & $0.700_{\pm 0.02}$ & $0.719_{\pm 0.01}$ & & $0.937_{\pm 0.01}$ & $0.727_{\pm 0.03}$ & $0.750_{\pm 0.03}$ \\
& WiKG (24’CVPR) & $0.891_{\pm 0.02}$ & $0.632_{\pm 0.05}$ & $0.645_{\pm 0.08}$ & & $0.919_{\pm 0.03}$ & $0.679_{\pm 0.02}$ & $0.700_{\pm 0.03}$ & & $0.942_{\pm 0.02}$ & $0.753_{\pm 0.05}$ & $0.756_{\pm 0.05}$ \\
& MiCo (25’MICCAI) & $0.884_{\pm 0.03}$ & $0.636_{\pm 0.06}$ & $0.656_{\pm 0.06}$ & & $0.924_{\pm 0.02}$ & $0.708_{\pm 0.02}$ & $0.715_{\pm 0.05}$ & & $\underline{0.945_{\pm 0.02}}$ & $0.752_{\pm 0.03}$ & $0.774_{\pm 0.03}$ \\

& TopMIL (23’NeurIPS) & $0.885_{\pm 0.04}$ & $0.637_{\pm 0.05}$ & $0.650_{\pm 0.06}$ & & $0.892_{\pm 0.03}$ & $0.672_{\pm 0.05}$ & $0.689_{\pm 0.05}$ & & $0.936_{\pm 0.02}$ & $0.754_{\pm 0.05}$ & $0.775_{\pm 0.05}$ \\
& ViLaMIL (24’CVPR) & $0.826_{\pm 0.09}$ & $0.552_{\pm 0.13}$ & $0.572_{\pm 0.14}$ & & $0.915_{\pm 0.02}$ & $0.660_{\pm 0.05}$ & $0.700_{\pm 0.04}$ & & $0.924_{\pm 0.03}$ & $0.738_{\pm 0.07}$ & $0.747_{\pm 0.07}$ \\
&ConcepPath (24’npj Digit Med)  & $0.898_{\pm 0.04}$ & $\underline{0.680_{\pm 0.03}}$ & $\underline{0.689_{\pm 0.04}}$ & & $\underline{0.927_{\pm 0.02}}$ & $0.711_{\pm 0.01}$ & $0.732_{\pm 0.02}$ & & $0.943_{\pm 0.02}$ & $\underline{0.775_{\pm 0.03}}$ & $\underline{0.793_{\pm 0.03}}$ \\

& FOCUS (25’CVPR) & $0.888_{\pm 0.04}$ & $0.643_{\pm 0.04}$ & $0.657_{\pm 0.06}$ & & $0.925_{\pm 0.01}$ & $\underline{0.715_{\pm 0.03}}$ & $\underline{0.747_{\pm 0.02}}$ & & $0.934_{\pm 0.02}$ & $0.732_{\pm 0.04}$ & $0.750_{\pm 0.03}$ \\
& DyKo (Ours) & $\bm{0.912_{\pm 0.01}}$ & $\bm{0.697_{\pm 0.07}}$ & $\bm{0.713_{\pm 0.07}}$ & & $\bm{0.939_{\pm 0.02}}$ & $\bm{0.764_{\pm 0.02}}$ & $\bm{0.777_{\pm 0.01}}$ & & $\bm{0.952_{\pm 0.01}}$ & $\bm{0.806_{\pm 0.01}}$ & $\bm{0.817_{\pm 0.01}}$ \\
\midrule
\multirow{9}{*}{\rotatebox[origin=c]{90}{\textbf{RCC (3 classes)}}} 
& ABMIL (18’ICML) & $0.905_{\pm 0.05}$ & $0.689_{\pm 0.12}$ & $0.700_{\pm 0.13}$ & & $0.930_{\pm 0.02}$ & $0.794_{\pm 0.04}$ & $0.824_{\pm 0.03}$ & & $0.941_{\pm 0.02}$ & $0.844_{\pm 0.02}$ & $0.866_{\pm 0.02}$ \\
& TransMIL (21’NeurIPS)& $0.926_{\pm 0.04}$ & $0.720_{\pm 0.11}$ & $0.732_{\pm 0.12}$ & & $0.936_{\pm 0.03}$ & $0.806_{\pm 0.04}$ & $0.832_{\pm 0.04}$ & & $0.941_{\pm 0.03}$ & $0.826_{\pm 0.04}$ & $0.853_{\pm 0.04}$ \\
& RRTMIL (24’CVPR) & $0.849_{\pm 0.06}$ & $0.613_{\pm 0.12}$ & $0.631_{\pm 0.15}$ & & $0.941_{\pm 0.03}$ & $\underline{0.836_{\pm 0.03}}$ & $0.852_{\pm 0.03}$ & & $0.954_{\pm 0.01}$ & $\underline{0.865_{\pm 0.00}}$ & $\underline{0.879_{\pm 0.01}}$ \\
& WiKG (24’CVPR) & $0.857_{\pm 0.04}$ & $0.620_{\pm 0.08}$ & $0.653_{\pm 0.10}$ & & $\underline{0.952_{\pm 0.03}}$ & $0.824_{\pm 0.07}$ & $0.843_{\pm 0.06}$ & & $0.956_{\pm 0.02}$ & $0.830_{\pm 0.03}$ & $0.859_{\pm 0.03}$ \\
& MiCo (25’MICCAI) & $0.910_{\pm 0.06}$ & $0.748_{\pm 0.15}$ & $0.754_{\pm 0.15}$ & & $0.933_{\pm 0.02}$ & $0.803_{\pm 0.05}$ & $0.831_{\pm 0.05}$ & & $\underline{0.961_{\pm 0.02}}$ & $0.828_{\pm 0.03}$ & $0.844_{\pm 0.03}$ \\

& TopMIL (23’NeurIPS) & $0.817_{\pm 0.14}$ & $0.687_{\pm 0.19}$ & $0.757_{\pm 0.15}$ & & $0.896_{\pm 0.08}$ & $0.699_{\pm 0.21}$ & $0.770_{\pm 0.15}$ & & $0.931_{\pm 0.02}$ & $0.816_{\pm 0.02}$ & $0.842_{\pm 0.02}$ \\
& ViLaMIL (24’CVPR) & $0.926_{\pm 0.04}$ & $0.777_{\pm 0.10}$ & $0.785_{\pm 0.11}$ & & $0.942_{\pm 0.02}$ & $0.816_{\pm 0.05}$ & $0.847_{\pm 0.03}$ & & $0.950_{\pm 0.02}$ & $0.817_{\pm 0.04}$ & $0.850_{\pm 0.04}$ \\
&ConcepPath (24’npj Digit Med)  & $\underline{0.934_{\pm 0.04}}$ & $0.775_{\pm 0.10}$ & $0.797_{\pm 0.10}$ & & $0.945_{\pm 0.03}$ & $0.812_{\pm 0.05}$ & $0.840_{\pm 0.05}$ & & $0.954_{\pm 0.02}$ & $0.864_{\pm 0.01}$ & $0.874_{\pm 0.01}$ \\
& FOCUS (25’CVPR) & $0.931_{\pm 0.01}$ & $\underline{0.788_{\pm 0.03}}$ & $\underline{0.799_{\pm 0.03}}$ & & $0.941_{\pm 0.02}$ & $0.819_{\pm 0.06}$ & $\underline{0.860_{\pm 0.06}}$ & & $0.959_{\pm 0.02}$ & $0.849_{\pm 0.03}$ & $0.869_{\pm 0.03}$ \\
& DyKo (Ours) & $\bm{0.952_{\pm 0.02}}$ & $\bm{0.839_{\pm 0.02}}$ & $\bm{0.858_{\pm 0.02}}$ & & $\bm{0.962_{\pm 0.02}}$ & $\bm{0.851_{\pm 0.05}}$ & $\bm{0.879_{\pm 0.04}}$ & & $\bm{0.979_{\pm 0.03}}$ & $\bm{0.882_{\pm 0.05}}$ & $\bm{0.906_{\pm 0.04}}$ \\
\bottomrule
\bottomrule
\end{tabular}}
\end{adjustbox}
\label{tab1} 
\end{table*}
\endgroup

We evaluate DyKo on four publicly available real-world histopathology datasets. CAMELYON16 \cite{bejnordi2017diagnostic},  NSCLC \cite{tomczak2015review}, UBC-OCEAN \cite{asadi2024machine}, and TCGA-RCC \cite{tomczak2015review}. NSCLC, UBC-OCEAN, and TCGA-RCC use 4-fold cross-validation (60\%/15\%/25\% train/val/test), while CAMELYON16 retains its predefined 270-train/129-test split with the training set divided into 4 train/val folds (3:1) and the test set fixed. For the few-shot experiments (4, 8, and 16-shot), we define a N-shot training set by randomly sampling $N$ WSIs per class from the training set of each fold. The validation set and test set for that fold remain unchanged. For fair comparison, we train all methods under a unified configuration. We preprocess WSIs using the TITAN \cite{ding2024titan} to extract features from 448$\times$448 patches at 20$\times$ magnification, and these same features are used for all baseline methods to ensure parity. To perform K-means clustering, DyKo leverages the Faiss \cite{johnson2019billion} library to accelerate the computation on GPUs. DyKo utilizes the TITAN model as the backbone for both encoders and constructs its knowledge base from Quilt-1M. Crucially, all prompt-based baselines are also implemented using the TITAN text encoder and the same class-level pathological descriptions (Sec 3.4) to ensure a fair comparison. Key hyperparameters for DyKo include 10 visual prototypes (corresponding to the 10 output classes of the cluster head), 16 learnable prompt tokens, and the selection of 10 concepts for semantic enrichment per prototype. We empirically set the temperature parameter $\tau$ to 0.1 and the SC loss weight $\lambda$ to 1.0. We evaluate performance using Accuracy, F1-Score, and AUC. All experiments are conducted using PyTorch 2.1.2 and CUDA 12.2 on Python 3.8 with NVIDIA RTX 3080Ti GPUs.

\begin{figure*}[t!]
\centering
\includegraphics[scale=0.2]{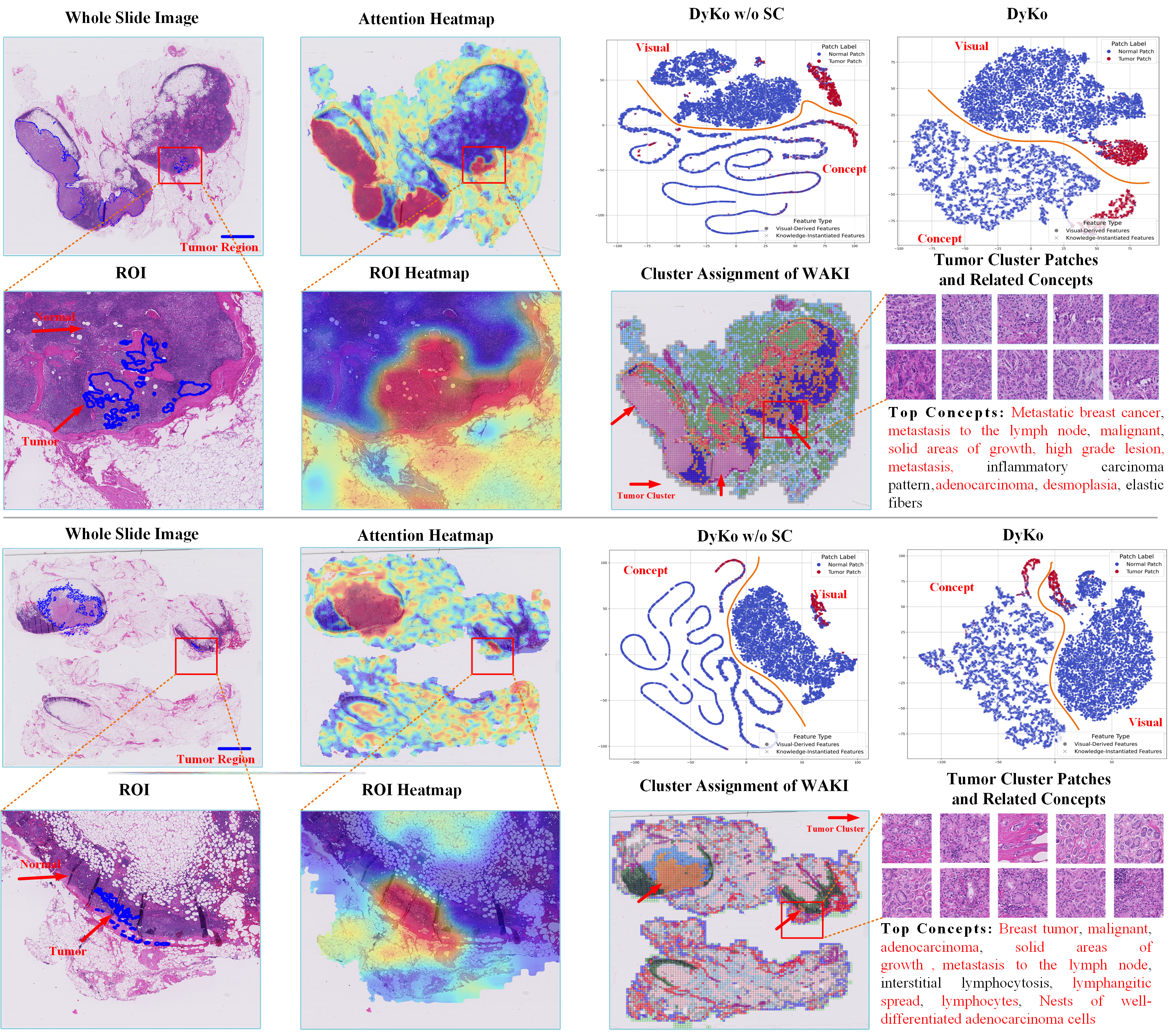}
\caption{Qualitative interpretability analysis of DyKo. The top row of panels illustrates the process from the WSI to its corresponding Attention Heatmap, along with the t-SNE visualization of feature distributions for DyKo with and without SC loss. The bottom row of panels provides a detailed view of the Region of Interest (ROI), its corresponding heatmap (ROI Heatmap), the cluster assignments from WAKI, and highlights the high-attention Tumor Cluster Patches with their related pathological concepts.}
\label{fig_Heatmap_concepts}
\end{figure*}

\subsection{Comparisons with State-of-the-Art}
We benchmark DyKo against nine sota methods to evaluate its performance. These include five canonical MIL architectures (ABMIL\cite{ilse2018attention}, TransMIL\cite{shao2021transmil}, RRTMIL\cite{tang2024feature}, WiKG\cite{li2024dynamic}), MiCo \cite{li2025mico} and four prompt-based approaches (TopMIL \cite{qu2023rise}, ViLa-MIL \cite{shi2024vila}, ConcepPath \cite{zhao2024aligning}, FOCUS \cite{guo2025focus}). 

As detailed in Table \ref{tab1}, DyKo establishes new state-of-the-art performance across all evaluation scenarios. The model's superiority is particularly pronounced in the most data-efficient (few-shot) settings. For instance, in the 4-shot CAMELYON16 setting, DyKo achieves an AUC of 0.871, surpassing the next-best prompt-based method (FOCUS) by a significant margin of 4.0\%. This lead widens in the 8-shot setting, where DyKo (0.956 AUC) outperforms the FOCUS by 3.8\%. The model maintains this lead even as more data becomes available, attaining a 0.961 AUC in the 16-shot setting, which is 2.7\% higher than FOCUS. This advantage extends to complex multi-class classification, where DyKo achieves a 0.806 F1 on the 5-class UBC dataset (16-shot), outperforming the strongest baseline by 3.1\%. These consistent gains across diverse experimental settings provide empirical validation for DyKo's WSI-adaptive knowledge instantiation mechanism, demonstrating its superiority over both static knowledge approaches and purely visual methods.

\begin{table*}[t!]
\centering
\caption{Ablation study of DyKo on CAMELYON16 under 4-, 8-, and 16-shot settings}
\setlength{\tabcolsep}{10pt} 
\renewcommand{\arraystretch}{1.2} 
\begin{adjustbox}{width=\textwidth}
\begin{tabular}{c c ccc @{\qquad} ccc @{\qquad} ccc}
\toprule
& \multirow{2}{*}{\textbf{Methods}} & \multicolumn{3}{c}{\textbf{4-shot}} & \multicolumn{3}{c}{\textbf{8-shot}} & \multicolumn{3}{c}{\textbf{16-shot}} \\
\cmidrule(lr){3-5} \cmidrule(lr){6-8} \cmidrule(lr){9-11} 
& & AUC & F1 & ACC & AUC & F1 & ACC & AUC & F1 & ACC\\
\midrule
& w/o WAKI & $0.773_{\pm 0.09}$ & $0.740_{\pm 0.11}$ & $0.764_{\pm 0.12}$ & $0.925_{\pm 0.04}$ & $0.897_{\pm 0.05}$ & $0.907_{\pm 0.05}$ & $0.951_{\pm 0.02}$ & $0.909_{\pm 0.02}$ & $0.919_{\pm 0.02}$ \\
& w/o DSCA & $0.756_{\pm 0.11}$ & $0.721_{\pm 0.14}$ & $0.746_{\pm 0.12}$ & $0.921_{\pm 0.03}$ & $0.888_{\pm 0.02}$ & $0.899_{\pm 0.01}$ & $0.948_{\pm 0.17}$ & $0.923_{\pm 0.02}$ & $0.930_{\pm 0.20}$ \\
& w/o SC & $0.750_{\pm 0.08}$ & $0.736_{\pm 0.13}$ & $0.760_{\pm 0.12}$ & $0.927_{\pm 0.02}$ & $0.891_{\pm 0.01}$ & $0.918_{\pm 0.01}$ & $0.954_{\pm 0.02}$ & $0.906_{\pm 0.04}$ & $0.915_{\pm 0.03}$ \\
& DyKo  & $\bm{0.871_{\pm 0.11}}$ & $\bm{0.827_{\pm 0.08}}$ & $\bm{0.841_{\pm 0.07}}$ &  $\bm{0.956_{\pm 0.02}}$ & $\bm{0.923_{\pm 0.02}}$ & $\bm{0.930_{\pm 0.01}}$ &  $\bm{0.961_{\pm 0.03}}$ & $\bm{0.943_{\pm 0.01}}$ & $\bm{0.948_{\pm 0.01}}$ \\
\bottomrule
\end{tabular}
\end{adjustbox}
\label{tab_aba} 
\end{table*}
\subsection{Ablation and Analysis}
\noindent{\textbf{Ablation Studies.}} 
To validate the contribution of each key component within DyKo, we conduct a ablation study on the CAMELYON16 dataset. The results are presented in Table \ref{tab_aba}. The results confirm that each component provides a meaningful contribution to the overall performance of the model. In the 4-shot setting, the most significant performance degradation is observed in the w/o SC variant. The AUC drops sharply from 0.871 to 0.750. This result underscores the critical role of the SC loss in regularizing the feature space and mitigating semantic drift. Furthermore, removing the WAKI module (w/o WAKI), which forces the model to rely only on the visual features stream, also leads to a substantial drop in performance (AUC from 0.871 to 0.773). This confirms that dynamically instantiating WSI-specific knowledge is a key driver of DyKo's effectiveness. Likewise, the absence of the DSCA fusion module (w/o DSCA), which replaces the text-guided cross-attention with a simpler method that averages the scores from independently aggregated streams, results in a considerable performance decrease. This highlights the importance of its mechanism for effectively integrating the visual and semantic information streams.

\noindent{\textbf{Interpretability.}} As shown in Figure \ref{fig_Heatmap_concepts}, we first visualize DyKo's analysis of cases from the CAMELYON16 dataset under a 16-shot setting. The model's attention heatmap demonstrates a strong capability to accurately localize diagnostically relevant tumor regions. Additionally, we conduct a patch-level t-SNE\cite{van2008visualizing} analysis, using pixel-level annotations to color-code patches as normal (blue) or tumor (red). We compare two versions: DyKo trained with our proposed SC loss and a variant trained without it (w/o SC).This comparison consistently reveals that without this constraint, the model exhibits severe semantic drift; the knowledge-instantiated features (marked 'x') become inseparable and completely dissociated from their corresponding visual features (marked 'o'). In contrast, the DyKo trained with SC loss enforces strong structural alignment, pulling the visual and knowledge-instantiated feature spaces into cohesive, separable and class-distinct clusters. This visually confirms that the SC loss is crucial for anchoring semantics in visual evidence and preventing the model from learning ungrounded concepts.

Building on this validated semantic alignment, DyKo decomposes the WSI into data-driven morphological clusters, as shown in the "Cluster Assignment of WAKI" panel. This panel highlights high-attention tumor clusters, which are annotated with their most relevant pathological concepts retrieved by the WAKI module. Crucially, concepts highlighted in red within the figure signify those that were reviewed and confirmed by a physician as being accurate and representative of the cluster's morphology. For instance, the model correctly associates these tumor clusters with clinically relevant concepts such as \textit{malignant}, \textit{adenocarcinoma}, and \textit{metastasis to the lymph node}. This process validates the model's ability to link its internal visual representations to established clinical terminology.

\noindent{\textbf{Effects of the prototype Cluster Number.}}  We test different numbers of prototype clusters $M\in\{5, 10, 15\}$ in Appendix Table 4. The results show that $M=10$ performs best in the 4-shot setting (AUC: $0.871$). In the 8-shot and 16-shot settings, the performance across all three values is comparable. Therefore, $M=10$ represents a robust and well-balanced configuration across different data volumes.

\noindent{\textbf{Effects of the Selected Concept Number.}} We conduct an ablation study on the number of concepts $K \in \{5, 10, 15, 20\}$ for each prototype, with results detailed in Appendix Table 5. The experiments demonstrate that selecting the top 10 concepts for each prototype consistently achieves optimal performance across all tested scenarios. This indicates that $K=10$ provides the best balance between capturing core information and filtering out irrelevant noise.

\noindent{\textbf{Effects of the Sample Number of Concept Feature Construction.}} We analyze the sample size $N_{C} \in \{100, 500, 1000, 2000\}$ for knowledge refinement in Appendix Table 6. We find that the optimal value of $N_{C}$ depends on the amount of available supervised data. In the 4-shot setting, performance peaks at $N_{C}=1000$. In contrast, in the more data-rich 8-shot and 16-shot settings, performance continuously improves as $N_{C}$ increases, indicating that more external knowledge can be effectively utilized. 

\noindent{\textbf{Effects of LLMs for Prompt Generation.}} We compare prompts generated by four different LLMs (DeepSeek-R1, Gemini-Pro-2.5, GPT-4.1, and Claude-3.5-Sonnet) in Appendix Table 7. The results show that more advanced LLMs, such as Claude-3.5-Sonnet and GPT-4.1, have a significant advantage in the data-scarce 4-shot setting.

\noindent{\textbf{Effects of the Pathology Foundation Model Encoder.}} We evaluate three pathology foundation models (QuiltNet, CONCH, and TITAN) as feature extractors in Appendix Table 8. TITAN demonstrates a definitive lead across all few-shot settings. For instance, in the 4-shot setting, TITAN's AUC of 0.871 surpasses the other models. This highlights that a powerful encoder is the cornerstone of achieving superior performance.

\noindent{\textbf{Effects of the Pathology Knowledge Base.}} We evaluate the effect of the knowledge base, we compare performance using concepts from Quilt-1M and a domain-specific resource (Pathology Outlines). As shown in Appendix Table 9, concepts from Quilt-1M consistently yield superior performance. However, DyKo also achieves highly competitive results with Pathology Outlines. This key finding demonstrates its generalization capability across diverse knowledge sources.

\section{Conclusions}
In this paper, we propose DyKo, a novel Dynamic Knowledge-guided Multiple Instance Learning framework designed to overcome the limitations of static descriptions in WSI analysis. DyKo introduces the WSI-Adaptive Knowledge Instantiation module, which dynamically identifies visual prototypes within each slide and retrieves relevant pathological concepts from an external knowledge base to synthesize tailored semantic representations for each instance. To ensure these dynamic features remain grounded in visual evidence,we further develop a Structural Consistency loss that enforces topological alignment between knowledge-instantiated features and original visual features. Extensive experiments on four real-world cancer datasets validate DyKo's superiority over state-of-the-art methods in few-shot WSI classification.

\section*{Acknowledgement} 
This work was supported in part by Xinjiang Uygur Autonomous Region Key R\&D program (No. 2024B03039-3), the National Natural Science Foundation of China (Nos. U25A20449, U24A20256), the Natural Science Foundation of Hunan Province (No. 2025JJ50374), the Scientific Research Fund of Hunan Provincial Education Department (No. 23A0020), the central government guides local funds for scientific and technological development of China (No. ZYYD2025QY25), and the Central South University Innovation-Driven Research Programme (No. 2023CXQD018). This work was carried out in part using computing resources at the High-Performance Computing Center of Central South University.

{
    \small
    \bibliographystyle{ieeenat_fullname}
    \bibliography{main}
}

\end{document}